\documentclass[letterpaper]{article} %
\usepackage{aaai2027}  %
\usepackage[hyphens]{url}  %
\usepackage{graphicx} %
\usepackage{natbib}  %
\usepackage{caption} %
\usepackage{algorithm}
\usepackage{algorithmic}

\usepackage{newfloat}
\usepackage{listings}
\DeclareCaptionStyle{ruled}{labelfont=normalfont,labelsep=colon,strut=off} %
\floatstyle{ruled}
\newfloat{listing}{tb}{lst}{}
\floatname{listing}{Listing}

\usepackage{booktabs}
\usepackage{amsmath}
\usepackage{multirow}

\title{Lost in the Canvas: Suppress-Release Decoding Against Length-Induced Degeneration in Diffusion Language Models}
\author{
    Yumo Fan,
    Zhiyun Jiang\corresponding,
    Zhenzhong Lan\corresponding
}
\affiliations{
    Westlake University\\
    Hangzhou, China\\
    yf199@duke.edu, jiangzhiyun@westlake.edu.cn
}

\definecolor{applinkcolor}{rgb}{0.10,0.27,0.60}
\DeclareRobustCommand{\appdest}[1]{\ifvmode\pdfdest name{#1} xyz\relax
  \else\raisebox{2.6ex}[0pt][0pt]{\pdfdest name{#1} xyz\relax}\fi}
\DeclareRobustCommand{\applink}[2]{\leavevmode\pdfstartlink attr{/Border [0 0 0]} goto name{#1}%
  \textcolor{applinkcolor}{#2}\pdfendlink}

\begin{document}

\maketitle

\begin{abstract}
Diffusion language models (DLMs) generate text by iteratively denoising a masked sequence and committing tokens whose confidence exceeds a threshold. We find that, under confidence-based decoding, DLMs exhibit increasingly severe degeneration in open-ended generation as the maximum generation length grows. We attribute the failure modes to the token-commitment schedule: global decoding commits far-ahead tokens too early, causing premature termination, whereas blockwise decoding can delay effective termination across blocks and produce repetitive continuations.
Motivated by this analysis, we introduce \textbf{Suppress-Release Decoding (SRD)}, a training-free strategy that dynamically rescales token confidence. Early in denoising, SRD suppresses far-ahead positions to prevent premature commitments. Later, it releases these positions in parallel to complete the sequence while reducing repetition. Across two masked DLM families (LLaDA and Dream) and four open-ended generation benchmarks, SRD achieves the lowest degeneration in nearly every setting and the highest accuracy in most, with larger improvements at longer generation lengths.
\end{abstract}

\begin{links}
    \link{Code}{https://github.com/Yumo199/Suppress-Release-Decoding}
\end{links}

\section{Introduction}
Autoregressive models(ARMs) based on Transformer architecture generate text one token through one forward from left to right \citep{c:22}, while Diffusion language models (DLMs) generate a whole sequence in parallel by iteratively denoising a masked sequence, and can unmask tokens in any order \citep{austin2023structureddenoisingdiffusionmodels, lou2024discretediffusionmodelingestimating, sahoo2024simpleeffectivemaskeddiffusion}. Recent open-weight DLMs such as LLaDA and Dream match autoregressive models of similar size on many tasks \citep{nie2025largelanguagediffusionmodels, ye2025dream7bdiffusionlarge}, making parallel generation a practical alternative rather than a research curiosity.

Because a DLM can unmask any subset of positions at each step, its decoding strategy, which tokens to unmask and in what order, sets both its speed and its quality. The dominant approach is confidence-based parallel decoding, which unmasks every position whose predicted confidence passes a threshold \citep{chang2022maskgitmaskedgenerativeimage, wu2025fastdllmtrainingfreeaccelerationdiffusion}. The threshold can act on the whole sequence at once (global decoding) or inside a fixed left-to-right window (block decoding), and since global decoding tends to produce noticeably worse text \citep{nie2025largelanguagediffusionmodels}, block decoding is the common practice \citep{arriola2025blockdiffusioninterpolatingautoregressive}. Recent work refines these strategies by adapting the per-step budget, softening the window, or reweighting confidence \citep{israel2025acceleratingdiffusionllmsadaptive, luo2026dsbdynamicslidingblock, wang2026creditdecodingacceleratingparalleldecoding, park2026confidencemisleadssuffixanchoring, ye2025dream7bdiffusionlarge}. Most of this effort, however, targets decoding speed rather than text quality, and how these strategies behave when the preset generation length is larger than the answer needs has rarely been measured.

\begin{figure*}[t]
\centering
\includegraphics[width=0.92\textwidth]{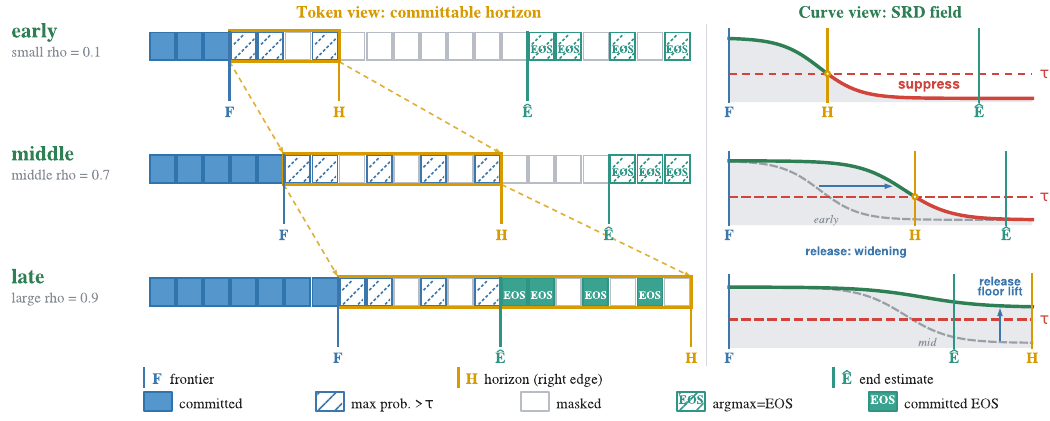}
\caption{\textbf{SRD at a glance,} shown at different decoding stages. SRD
multiplies each masked position's confidence by a field built from a suppression curve of the
distance from the frontier $F$ and a floor that rises with the progress $\rho$. The orange box is
the resulting \textbf{committable horizon}, the range from $F$ to the horizon $H$ inside which a
confident token can still pass the threshold $\tau$. Left, the token view: hatched tokens are confident enough to commit, and green marks positions predicted (dashed)
or committed (solid) as EOS. Right, the curve view: the
field against position, with the threshold dashed in red. 
\textbf{Early}, the horizon is local, so
the trailing EOS predictions at $\hat{E}$ stay suppressed, which prevents the truncation of global
decoding. 
\textbf{Middle}, the suppression curve stretches with progress and the horizon widens.
\textbf{Late}, the rising floor lifts the field over $\tau$ everywhere, the EOS at $\hat{E}$
commit, avoiding the repetition of block decoding. ($\hat{E}$ itself
shifts as more content is written.)}
\label{fig:teaser}
\end{figure*}

Faster decoding is worth little when the text it produces is degraded, and the stakes are high for open-ended generation, the largest category of real-world language model use \citep{chatterji2025howpeopleusechatgpt, zhao2024wildchat1mchatgptinteraction, handa2025economictasksperformedai}, where the generation length must be preset before the answer length is known.

We find that the commonly used decoding strategies degenerate on these tasks as the preset generation length grows, and we trace both failure modes to the token unmasking order (Figure~\ref{fig:length-sensitivity}). Global decoding can unmask any position at any step, so trailing end-of-sequence (EOS) tokens commit before the content ahead of them is written, which thus truncates the response. Block decoding confines unmasking to a left-to-right window, so the trailing EOS cannot commit for most of the decode progress, the model sees no termination signal, and it pads the output with repetition once the meaningful content is finished. Both failures begin with tokens committed when they should not be, so we suppress such positions before they commit.

Guided by this diagnosis, we introduce \textbf{suppress-release decoding (SRD)}, a training-free strategy that multiplies each token's confidence by a factor before unmask. The factor depends on two quantities: the token's distance from the unmasked prefix, and how far decoding has progressed. Early in decoding it lowers the confidence of far-ahead tokens, which prevents the premature EOS that truncates global decoding. Late in decoding the factor returns to one, which releases the mature far positions in parallel and lets the model place the EOS once, avoiding the repetition of block decoding (Figure~\ref{fig:teaser}). SRD needs no training, no architecture change, and one hyperparameter setting, tuned on LLaDA-8B-Instruct and reused unchanged for every model, benchmark, and generation length. On two open-weight DLMs, LLaDA-8B-Instruct and Dream-v0-Instruct-7B, and four open-ended benchmarks, it achieves the lowest degeneration in every setting while maintaining or improving accuracy. As the generation length grows from 256 to 1024, its margin over block decoding on IFEval widens from 2.1 to 14.9 degeneration points on LLaDA and from 8.6 to 20.0 on Dream, and unlike the baselines its accuracy, output length, and content density stay stable.

\section{Related Work}

\subsection{Diffusion Language Models}
Diffusion language models replace left-to-right generation with iterative denoising over a masked sequence \citep{austin2023structureddenoisingdiffusionmodels, sahoo2024simpleeffectivemaskeddiffusion}, and the LLaDA and Dream families scaled this to competitive open-weight systems \citep{nie2025largelanguagediffusionmodels, ye2025dream7bdiffusionlarge, zhu2025llada15variancereducedpreference, bie2025llada20scalingdiffusionlanguage, bie2026llada21speedingtextdiffusion}. At each step a confidence-based strategy unmasks a subset of positions, either globally over the whole sequence or inside a fixed left-to-right block, and this thresholded selection underpins most practical DLM inference \citep{chang2022maskgitmaskedgenerativeimage, wu2025fastdllmtrainingfreeaccelerationdiffusion, arriola2025blockdiffusioninterpolatingautoregressive}. Later work adapts the per-step budget or softens the block boundary: sequence-level agreement, trace credits, confidence trajectories, and early convergence set how many tokens to accept, while sliding, delimiter-aligned, uncertainty-deferring, or convolutional windows loosen the block \citep{israel2025acceleratingdiffusionllmsadaptive, wang2026creditdecodingacceleratingparalleldecoding, chen2025beyondconfidenceadaptivecoherent, li2026diffusionlanguagemodelsknow, luo2026dsbdynamicslidingblock, lu2026adablockdllmsemanticawarediffusionllm, shu2026deferredcommitmentdecodingdiffusion, seo2025fastfluentdiffusionlanguage}. These methods still bound unmasking with a window whose size is the controlled quantity. SRD instead suppresses far positions early and progressively releases them as decoding proceeds, so both the early locality and its late release come from one field, with global bidirectional attention kept intact.

\subsection{Degeneration in DLMs}
Repetition and other text degeneration are long-standing failures of neural generation, addressed in autoregressive models by decoding-time interventions and anti-repetition training objectives \citep{holtzman2020curiouscaseneuraltext, welleck2019neuraltextgenerationunlikelihood, xu2022learningbreakloopanalyzing}. In masked DLMs, degeneration is instead coupled to the preset generation length. Remedies either retrain the model, with distinct padding tokens or native variable-length generation, or edit the length at decoding time by growing or shrinking the sequence \citep{kim2025rainbowpaddingmitigatingearly, yang2025diffusionllmnativevariable, yang2026rhotexttteostrainingfreebidirectionalvariablelength, li2025fixedtrainingfreevariablelengthdenoising}, and interpretability work shows that suffix EOS representations carry sequence-level information \citep{breckner2026diffusionllmsthinkeosbyeos}. Closest to ours, suffix anchoring rescales confidence near manually inserted anchors, with progress measured by the mask ratio \citep{park2026confidencemisleadssuffixanchoring}. These approaches rely on dedicated length controllers, sequence edits, or inserted anchors. SRD leaves the sequence untouched, treats truncation and repetition as two manifestations of a single unmasking-order problem, and reads progress from the model's own predictions: its distinctive element is an anchor-free, EOS-relative progress coordinate and a release timed by it.

\section{Diagnosis: Unmasking Order and Length Sensitivity}

\begin{figure}[t]
\centering
\includegraphics[width=0.95\columnwidth]{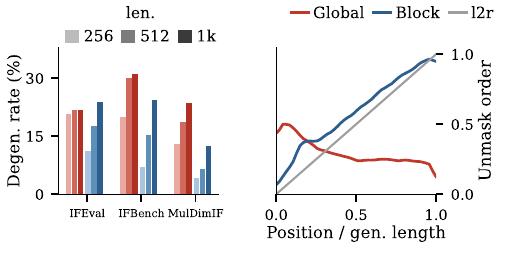}
\caption{\textbf{Length sensitivity on LLaDA-8B-Instruct.} Left: degeneration rate against generation length for both standard rules across benchmarks. Right: mean unmask order against absolute position on IFEval at length 256.}

\label{fig:length-sensitivity}
\end{figure}

We observe that on open-ended text-generation tasks \citep{holtzman2020curiouscaseneuraltext}, such as instruction following\citep{zhou2023instructionfollowingevaluationlargelanguage, fan2018hierarchicalneuralstorygeneration}, both LLaDA's official decoding strategies degenerate, global decoding or block decoding, as the preset generation length grows (Figure~\ref{fig:length-sensitivity}). 

\begin{figure}[!h]
\centering
\includegraphics[width=0.75\columnwidth]{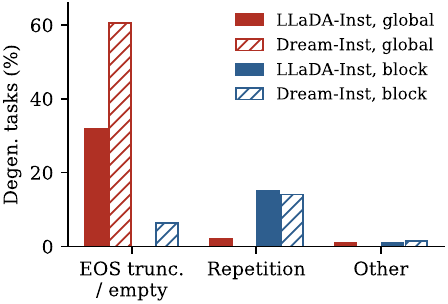}
\caption{\textbf{Degeneration type at generation length 1024} on LLaDA-8B-Instruct and Dream-v0-Instruct-7B, split by failure mode for each decoding strategy and pooled over the four open-ended benchmarks.}
\label{fig:degen-type}
\end{figure}

Block decoding lowers the level of degeneration, but the growth with length remains. Although the two rules share this length-sensitivity pattern, they degenerate in different ways (Figure~\ref{fig:degen-type}).

We attribute both failure modes to the unmasking order, and analyze them in turn.

\subsection{EOS Truncation under Global Decoding}
\begin{figure}[!h]
\centering
\includegraphics[width=0.72\columnwidth]{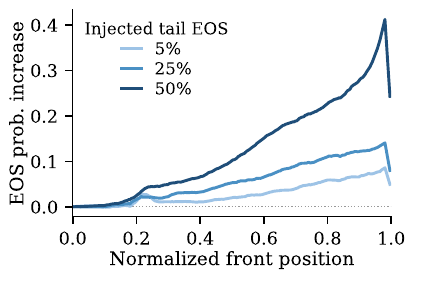}
\caption{\textbf{Back-contagion of EOS.} The probability of EOS increase at any positions in front of trailing EOS after manually committing the last 5, 25, or 50\% of a 512-token canvas as EOS.}
\label{fig:backcontagion}
\end{figure}

Under global decoding, any position may be unmasked at any step, and the actual commit order is not necessarily left-to-right (Figure~\ref{fig:length-sensitivity}, right). On average, trailing EOS tokens begin to reach the threshold through middle denoising stage, while part of the content ahead of them is still masked, consistent with prior analyses of DLM decoding \citep{kim2025rainbowpaddingmitigatingearly, guo2026lostdiffusionuncoveringhallucination, park2026confidencemisleadssuffixanchoring}. The phenomenon will cause self-reinforcing EOS cascade: each trailing EOS tokens raises the EOS confidence of the positions still masked(Figure~\ref{fig:backcontagion}), so once enough of the tail has turned to EOS, front masked tokens would more likely be committed as EOS (\applink{tab:trunc-cases}{Table~\ref{tab:trunc-cases}} in the Appendix), and thus, the output comes out truncated, with the median global-decoding output far shorter than every other strategy (Figure~\ref{fig:lenbox}), or in the extreme entirely empty (Figure~\ref{fig:degen-type}). 

The longer the preset generation length, the more trailing positions predict EOS and the stronger the cascade, so the failure grows with length. 

The design of block diffusion prevents any token outside the current block from unmasking, which suppresses the commit of trailing EOS in the early stage that drives the cascade.

\subsection{Repetition under Block Decoding}

Unlike global decoding, block decoding  drifts into repetition, which often happens in the generation of autoregressive models \citep{holtzman2020curiouscaseneuraltext, welleck2019neuraltextgenerationunlikelihood, xu2022learningbreakloopanalyzing}, but the cause here is different. 

DLMs are trained to denoise full sequences in which the model can see an unmasked EOS region at the end \citep{nie2025largelanguagediffusionmodels}, so during global decoding the model can unmask EOS early as termination signal and arrange the content accordingly. However, under block decoding, every earlier block must be fully written before the output can stop which prevents EOS unmasking at the end during most of denoising stage. The model thus keeps treating every masked position as content still to write and pads the output with repetition when it doesn't know what to write: on IFEval at length 1024, 21\% of block outputs collapse into repetition loops and the median output runs to 270 tokens.

A visible termination signal mitigates this repetition, which we test directly in Table~\ref{tab:eosinject}: pre-planting a single EOS at the position where SRD stops on the same task, so that block decoding can see where the output should end, sharply reduces repetition: the repetition-loop rate falls from 21\% to 7\% and the median output from 270 to 67 tokens. This identifies the missing termination signal as a key driver of block repetition.

In practice, however, it is impossible to know in advance where the model wants to end, therefore, SRD provides the end estimate $\hat{E}$ (Equation~\ref{eq:ehat}), reading the model's own EOS predictions to locate that position.

\begin{table}[t]

\centering
\small
\setlength{\tabcolsep}{5pt}
\begin{tabular}{@{}ll|ccc@{}}
\toprule
 & & Degen. & Repeat & Median \\
 & & (\%) & (\%) & tokens \\
\midrule
\multirow{2}{*}{IFEval} & Block & 23.8 & 21.1 & 270 \\
 & \; + planted EOS & \textbf{15.3} & \textbf{7.2} & 67 \\
\bottomrule
\end{tabular}
\caption{\textbf{EOS injection under block decoding} on LLaDA-8B-Instruct IFEval at length 1024, before and after pre-planting one EOS at the position where SRD stops the same task.}
\label{tab:eosinject}
\end{table}

\section{Method}
A model's output should not degrade merely because the preset generation length is increased, as long as the generation length is sufficient to generate the content. 
We thus propose \textbf{Suppress-Release Decoding (SRD)}, a training-free decoding strategy that multiplies each token's confidence by a factor before unmasking, suppressing far-ahead positions early and releasing them gradually as decoding progresses. 

\begin{figure*}[t]
\centering
\includegraphics[width=0.9\textwidth]{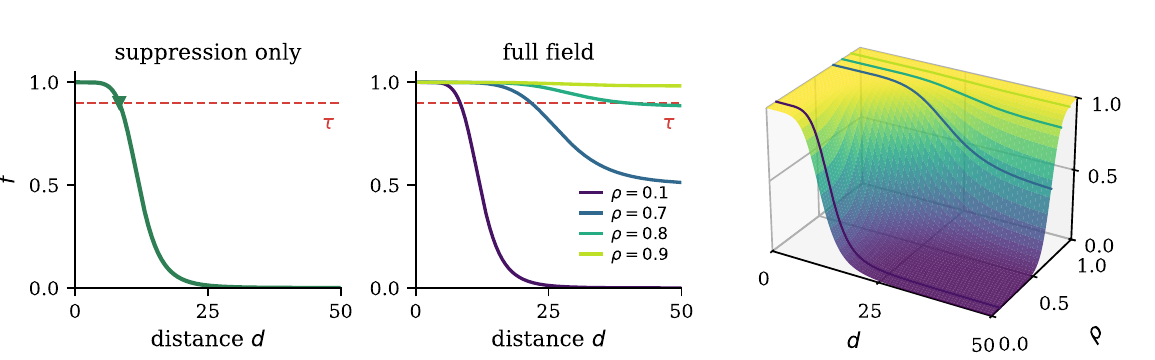}
\caption{\textbf{The Suppress-Release Decoding field} at $\hat{E}=200$. Left: the suppression curve $w(d)$ alone, without the release. Middle: the full field $f(d,\rho)$ at four progress values $\rho$. Right: $f$ over the whole $(d,\rho)$ plane.}
\label{fig:field}
\end{figure*}

\subsection{Preliminary: Confidence-Based Parallel Decoding}
Let $\mathbf{x}^{(t)} = (x^{(t)}_{1}, \ldots, x^{(t)}_{L})$ be the partially decoded sequence at
denoising step $t$, where $L$ is the preset generation length and noised positions hold the mask
token. Let $\mathcal{M}^{(t)} = \{\, i : x^{(t)}_{i} = \texttt{[MASK]} \,\}$ be the set of masked
positions. At each step the model predicts a token distribution over every masked position,
\begin{equation}
p_{\theta}\bigl(\cdot \mid \mathbf{x}^{(t)}, i\bigr), \qquad i \in \mathcal{M}^{(t)}.
\label{eq:pred}
\end{equation}
A confidence-based strategy assigns each masked position a confidence score $c^{(t)}_{i}$, such as
the maximum predicted probability, and unmasks a subset of high-confidence positions
\citep{chang2022maskgitmaskedgenerativeimage, wu2025fastdllmtrainingfreeaccelerationdiffusion}.
Global decoding unmasks every position with $c^{(t)}_{i} > \tau$, or the single most confident
one if none exceeds $\tau$. Block decoding applies the same strategy inside a fixed window that advances
block by block. SRD reweights $c^{(t)}_{i}$ after it is computed, so it applies to any choice of
confidence score.

We define the \textbf{frontier} $F^{(t)} = \min \mathcal{M}^{(t)}$ as the leftmost masked position and
the \textbf{distance} $d^{(t)}_{i} = \max\bigl(0, i - F^{(t)}\bigr)$ as how far position $i$ lies to its
right, and we let $a^{(t)}_{i} = \mathbf{1}\!\left[\arg\max_{v} p_{\theta}(v \mid \mathbf{x}^{(t)}, i) = \texttt{[EOS]}\right]$
mark an EOS argmax. We define the \textbf{end estimate} $\hat{E}^{(t)}$ as the leftmost position whose
masked suffix is at least a fraction $\theta$ EOS,
\begin{equation}
\hat{E}^{(t)} = \min\Bigl\{\, j \in \mathcal{M}^{(t)} : \frac{\sum_{i \in \mathcal{M}^{(t)},\, i \ge j} a^{(t)}_{i}}{\bigl|\{\, i \in \mathcal{M}^{(t)} : i \ge j \,\}\bigr|} \ge \theta \,\Bigr\},
\label{eq:ehat}
\end{equation}
and the \textbf{progress} $\rho^{(t)}$ as the fraction of that estimate already decoded,
\begin{equation}
\rho^{(t)} = \min\Bigl(1,\ \frac{F^{(t)}}{\hat{E}^{(t)}}\Bigr),
\label{eq:rho}
\end{equation}
which lives in position space, so progress is measured against where the model expects the answer to end rather than against the
preset length. When no masked suffix reaches the fraction $\theta$, we set $\hat{E}^{(t)} = L$.

\subsection{The Suppression Curve}
The first part of SRD suppresses positions
far from the frontier, by keeping the factor near one close to the frontier and lowers it smoothly for
positions farther ahead, which we call a suppression curve:
\begin{equation}
w(d) = \frac{1}{1 + (d / S)^{P}},
\label{eq:window}
\end{equation}
This is a smooth Butterworth curve \citep{butterworth1930theory} with scale $S$: the factor stays near one
within a distance $S$ of the frontier and then falls off beyond it at a steepness set by $P$. We
define the \textbf{horizon} as the range of positions whose rescaled confidence can still reach the
threshold, $w(d) > \tau$, running from the frontier out to
\begin{equation}
h = S\left(\frac{1-\tau}{\tau}\right)^{1/P}.
\label{eq:horizon}
\end{equation}
Beyond the horizon, the confidence is increasingly suppressed but never forced to zero, so a far
position is not forbidden from unmasking, only held below $\tau$. Because the EOS region lies far
beyond the frontier for most of decoding, this horizon keeps it suppressed, which prevents the
premature EOS unmasking of the Diagnosis and stops the output from ending before its content is written. When no position clears $\tau$, SRD commits the most confident non-EOS position among the eight leftmost masked positions (among all masked positions if those eight all predict EOS), so an uncertain step always advances the content and never commits a termination signal. Once every remaining masked position predicts EOS, the answer is complete and SRD returns it. The gains come from the field itself: global decoding given the same EOS-free fallback reaches 52.9\% and 46.0\% accuracy on LLaDA-8B-Instruct and Dream at length 1024, against 57.9\% and 60.1\% for SRD (\applink{tab:closest}{Table~\ref{tab:closest}} in the Appendix).

\subsection{The Release Curve}
A fixed horizon barely lets the far positions commit, but the still-masked remaining tokens become reliable
as its context fills in \citep{li2026diffusionlanguagemodelsknow}. The second part of SRD
therefore releases the far positions as decoding progresses, in two ways. 

First, the horizon widens.
We let the half-width grow with progress, replacing the fixed $S$ by
\begin{equation}
S(\rho) = S + \max\bigl(0,\ \hat{E} - F + \delta\bigr)\, \rho^{q},
\label{eq:travel}
\end{equation}
so the curve becomes $w(d,\rho) = 1/(1 + (d/S(\rho))^{P})$. Early, $S(\rho) \approx S$ keeps the reach
local. As progress rises, the $\rho^{q}$ term stretches the horizon over the still-masked span
between the frontier and the end estimate, with $q$ delaying the growth until progress is high and
$\delta$ carrying the reach just past $\hat{E}$. The horizon follows the frontier along the
sequence, borrowing the notion of a travelling front from reaction-diffusion systems
\citep{fisher1937wave, kolmogorov1937study, vansaarloos2003front}. Because the span
$\hat{E} - F$ shrinks as the frontier advances, this stretch acts over the middle of decoding, and
the final release of the whole canvas is left to the floor. 

Second, that floor rises under the
whole sequence and finally lifts the horizon away,
\begin{equation}
g_0(\rho) = \sigma\bigl(\kappa\, (\rho - \rho_c)\bigr) = \frac{1}{1 + e^{-\kappa (\rho - \rho_c)}},
\label{eq:gate}
\end{equation}
a logistic curve centered at $\rho_c$ (we use $\rho_c{=}0.7$) with sharpness $\kappa$. It stays near
$0$ while progress is below $\rho_c$, so the horizon still governs the early and middle decode, then
rises past $\rho_c$ and releases the far positions together rather than one at a time. Because $\hat{E}$ is re-estimated at every step, the release follows the model's current plan: when the model predicts most of an oversized canvas as EOS, $\hat{E}$ moves to the frontier and SRD releases that confident EOS tail early.

\subsection{The Full SRD Field}
Dropping the step index, the suppression curve and the release combine into the field
\begin{align}
f(d, \rho) &= g_0(\rho) + \bigl(1 - g_0(\rho)\bigr)\, w(d, \rho),
\label{eq:field}\\
\tilde{c}^{(t)}_{i} &= c^{(t)}_{i} \cdot f\bigl(d^{(t)}_{i}, \rho^{(t)}\bigr).
\label{eq:eff}
\end{align}
SRD multiplies every masked position's confidence by this field, and then unmask every $i \in \mathcal{M}^{(t)}$ with $\tilde{c}^{(t)}_{i} > \tau$, while falls
back to the non-EOS position described above when none reaches $\tau$,
so a stuck step always advances the content but never forces termination. \applink{alg:srd}{Algorithm~\ref{alg:srd}} in the Appendix lists the complete procedure. Figure~\ref{fig:field} shows the
field: the suppression curve alone without the release (left), the full field (middle), and the
whole $(d,\rho)$ surface (right). Block decoding is a limiting case of this field: a frontier-aligned hard window ($P \to \infty$) with no release (\applink{app:F}{Appendix F}).

\section{Experimental Setup}
\begin{table*}[t]
\centering
\small
\setlength{\tabcolsep}{3.9pt}
\begin{tabular}{@{}ll|ccc|ccc|ccc|ccc@{}}
\toprule
Model & Decoding Method & \multicolumn{3}{c|}{IFEval} & \multicolumn{3}{c|}{IFBench} & \multicolumn{3}{c|}{MulDimIF} & \multicolumn{3}{c}{COLLIE} \\
 & & 256 & 512 & 1024 & 256 & 512 & 1024 & 256 & 512 & 1024 & 256 & 512 & 1024\\
\midrule
\multicolumn{14}{@{}l}{\textbf{Accuracy} (\%), higher is better} \\
\multirow{5}{*}{LLaDA-Instruct} & Global decoding & 42.5 & 41.0 & 33.8 & 21.0 & 19.0 & 17.3 & 29.2 & 24.0 & 22.8 & 14.3 & 11.7 & 11.3 \\
 & Block decoding & 57.5 & 58.8 & 56.4 & 17.0 & 20.7 & \textbf{20.3} & 33.2 & 31.8 & 33.0 & 23.3 & 19.3 & 18.0\\
 & $\rho$-EOS & 46.8 & 46.8 & 45.5 & 17.7 & 16.7 & 19.0 & 27.4 & 27.4 & 26.0 & 26.0 & 25.0 & 25.0 \\
 & AdaBlock & 56.0 & 59.0 & 56.0 & 20.0 & 20.3 & 20.0 & \textbf{33.6} & 32.2 & 31.8 & 23.3 & 19.3 & 18.7 \\
 & SRD (ours) & \textbf{57.9} & \textbf{61.9} & \textbf{57.9} & \textbf{21.7} & \textbf{21.7} & 20.0 & 33.4 & \textbf{34.2} & \textbf{35.4} & \textbf{29.7} & \textbf{30.0} & \textbf{30.0}\\
\cmidrule(l){1-14}
\multirow{5}{*}{Dream-Instruct} & Global decoding & 22.6 & 25.3 & 21.3 & 14.0 & 13.0 & 12.3 & 20.2 & 21.4 & 19.0 & 10.0 & 9.7 & 8.7 \\
 & Block decoding & 51.6 & 51.0 & 51.4 & \textbf{17.7} & 17.7 & \textbf{18.3} & \textbf{33.8} & 32.8 & 32.6 & 13.7 & 12.7 & 12.3 \\
 & $\rho$-EOS & 45.1 & 44.9 & 44.7 & 14.7 & 15.0 & 14.7 & 26.8 & 27.2 & 27.6 & \textbf{20.3} & 20.3 & \textbf{20.3} \\
 & AdaBlock & 48.1 & 51.2 & 49.7 & 17.3 & \textbf{18.7} & 18.0 & 33.6 & \textbf{33.4} & 32.0 & 12.3 & 13.3 & 14.3 \\
 & SRD (ours) & \textbf{60.1} & \textbf{61.4} & \textbf{60.1} & 16.3 & 18.0 & 17.0 & 32.8 & 32.4 & \textbf{33.6} & \textbf{20.3} & \textbf{24.7} & \textbf{20.3} \\
\midrule
\multicolumn{14}{@{}l}{\textbf{Degeneration} (\%), lower is better} \\
\multirow{5}{*}{LLaDA-Instruct} & Global decoding & 20.7 & 21.8 & 21.8 & 20.0 & 30.0 & 31.0 & 13.0 & 18.8 & 23.6 & 57.7 & 77.7 & 77.7 \\
 & Block decoding & 11.3 & 17.7 & 23.8 & 7.0 & 15.3 & 24.3 & 4.2 & 6.4 & 12.6 & 1.0 & 2.3 & 4.0 \\
 & $\rho$-EOS & 22.9 & 24.0 & 23.8 & 19.0 & 20.7 & 19.7 & 9.2 & 10.6 & 11.2 & 12.0 & 11.3 & 11.3 \\
 & AdaBlock & 11.5 & 18.5 & 22.0 & 7.7 & 11.7 & 21.0 & 3.0 & 8.4 & 12.4 & 1.3 & 2.0 & 3.3 \\
 & SRD (ours) & \textbf{9.2} & \textbf{10.2} & \textbf{8.9} & \textbf{5.0} & \textbf{6.7} & \textbf{7.7} & \textbf{2.8} & \textbf{4.8} & \textbf{3.2} & \textbf{0.0} & \textbf{1.3} & \textbf{0.7} \\
\cmidrule(l){1-14}
\multirow{5}{*}{Dream-Instruct} & Global decoding & 44.5 & 41.8 & 53.2 & 60.3 & 63.7 & 68.7 & 36.2 & 36.0 & 45.4 & 87.3 & 85.3 & 90.7 \\
 & Block decoding & 16.5 & 19.4 & 25.0 & 14.3 & 18.7 & 24.3 & 4.8 & 8.2 & 9.4 & 34.0 & 34.0 & 34.7 \\
 & $\rho$-EOS & 22.4 & 24.4 & 24.8 & 29.0 & 30.3 & 29.7 & 12.8 & 13.0 & 13.0 & 30.7 & 31.0 & 31.0 \\
 & AdaBlock & 14.2 & 20.9 & 25.1 & 13.3 & 20.7 & 25.7 & 4.2 & 7.6 & 8.6 & 27.7 & 32.0 & 35.7 \\
 & SRD (ours) & \textbf{7.9} & \textbf{7.4} & \textbf{5.0} & \textbf{7.0} & \textbf{7.0} & \textbf{4.3} & \textbf{2.2} & \textbf{1.8} & \textbf{2.0} & \textbf{1.7} & \textbf{2.0} & \textbf{0.3} \\
\bottomrule
\end{tabular}
\caption{\textbf{Accuracy and degeneration rate at generation lengths 256, 512, and 1024} on LLaDA-8B-Instruct and Dream-v0-Instruct-7B, with accuracy from each benchmark's official checker on the text before the first EOS and bold marking the best strategy per column. SRD uses the same hyperparameters on both models. LLaDA-1.5 (\applink{tab:l15}{Table~\ref{tab:l15}}), NFE and TPF (\applink{tab:speed}{Table~\ref{tab:speed}} and \applink{tab:dream-nfe}{Table~\ref{tab:dream-nfe}}), paired bootstrap confidence intervals (\applink{app:K}{Appendix K}), and the comparison with suffix anchoring and DAEDAL (\applink{tab:closest}{Table~\ref{tab:closest}}) are in the Appendix.}
\label{tab:main}
\end{table*}

\label{sec:setup}

\textbf{Implementation Details.} We evaluate two open-weight masked DLMs from different families, LLaDA-8B-Instruct
\citep{nie2025largelanguagediffusionmodels} and Dream-v0-Instruct-7B \citep{ye2025dream7bdiffusionlarge}, in bf16
with greedy prediction, so each result comes from a single deterministic run. Results on LLaDA-1.5 \citep{zhu2025llada15variancereducedpreference} are in \applink{app:H}{Appendix H}. Dream predicts each position from the hidden state one step to its left, so we shift its logits as its official sampler does. Each benchmark is decoded at preset generation lengths of 256, 512, and
1024. All runs use a single NVIDIA RTX A5000, RTX 5000 Ada, RTX 6000 Ada, A100, or H800 GPU.

\textbf{Benchmarks and Baselines.} We evaluate on four open-ended text-generation benchmarks: IFEval
\citep{zhou2023instructionfollowingevaluationlargelanguage}, IFBench
\citep{pyatkin2025generalizingverifiableinstructionfollowing}, MulDimIF
\citep{ye2026muldimifmultidimensionalconstraintframework}, and COLLIE
\citep{yao2023colliesystematicconstructionconstrained}. Though global and block decoding (with blocks of 32 tokens) are the primary baselines, we also compare against $\rho$-EOS \citep{yang2026rhotexttteostrainingfreebidirectionalvariablelength} and AdaBlock \citep{lu2026adablockdllmsemanticawarediffusionllm} under their official settings, each with its original fallback, since $\rho$-EOS claims to control the EOS flood by shrinking and growing the canvas while AdaBlock softens the block boundary along semantic content.

\textbf{Hyperparameter Settings.} Every strategy shares the confidence threshold $\tau{=}0.9$. We sweep several combinations of hyperparameters on IFEval prompts 0--299 with LLaDA-8B-Instruct at length 512, and finally use
$S{=}12$, $P{=}6$, $\theta{=}0.6$, $\kappa{=}20$, $\rho_c{=}0.7$, $\delta{=}4$, and $q{=}4$ for SRD, unchanged for every other benchmark, model, and length. On the 241 IFEval prompts never used for tuning, SRD's advantage over block decoding is as large as on the tuning prompts (degeneration 8.3 / 8.7 / 9.1\% versus 10.0 / 17.8 / 26.1\% at lengths 256 / 512 / 1024, at equal or higher accuracy, \applink{tab:heldout}{Table~\ref{tab:heldout}} in the Appendix). The choice $S{=}12$ puts the early horizon of Equation~\ref{eq:horizon} at $h \approx 8$, matching the block size of 8 that the official LLaDA configuration uses \citep{nie2025largelanguagediffusionmodels}. We provide the ablation in \applink{tab:hp}{Table~\ref{tab:hp}} in the Appendix.

\textbf{Metrics.} All metrics are computed on the cleaned generation before the first EOS token.
\textbf{Accuracy} uses each benchmark's official checker, any empty output counts as a failure, and we
report prompt strict accuracy for IFEval and IFBench, and 01 scoring for MulDimIF. A sample counts
as \textbf{degenerate} when any of the following detectors fires: a duplicate 4-gram fraction above 0.5
\citep{welleck2019neuraltextgenerationunlikelihood}, an empty output
\citep{stahlberg2019nmtsearcherrors}, leaked pre-training template fragments or special-token
floods \citep{shaib2024detectionmeasurementsyntactictemplates}, or a single non-ASCII character
repeated over 20 times. As an auxiliary metric, we also report \textbf{information density}: the fraction
of distinct 4-grams \citep{li2016diversitypromotingobjectivefunctionneural} in the output divided
by its gzip compression ratio \citep{shaib2024standardizing}. We report \textbf{NFE}, the mean number of forward passes per task, and TPF, the total
committed tokens divided by the total forward passes, as hardware-independent costs. On one A100-80GB, a forward pass costs 0.11--0.12\,s under every strategy, so latency follows NFE.

\section{Results}

Across the four benchmarks, two
models, and three generation lengths, SRD has the lowest degeneration rate in every column while maintaining or
improving accuracy, with the largest accuracy gains on IFEval and COLLIE. 

\subsection{SRD Decouples Degeneration from Generation Length}
\begin{figure}[t]
\centering
\includegraphics[width=0.85\columnwidth]{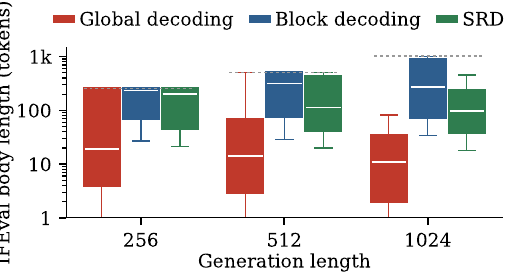}
\caption{\textbf{IFEval body length in tokens} on LLaDA-8B-Instruct at each generation length (dashed line). Boxes give the interquartile range, the 10th--90th percentile.}
\label{fig:lenbox}
\end{figure}

Table~\ref{tab:main} reports accuracy and degeneration. SRD has the lowest degeneration rate in every one of
the 24 columns and stays flat as the preset length grows, for example 9.2 / 10.2 / 8.9 on
IFEval for LLaDA-8B-Instruct, 7.9 / 7.4 / 5.0 for Dream, and at most 2.0 on COLLIE, while block decoding rises from 11.3 to 23.8 on IFEval and global
decoding reaches 77.7 on COLLIE. Figure~\ref{fig:lenbox} reflects the two failure modes in generation
length: the median output length of global-decoding shrinks from 19 to 11 tokens as the length grows
\citep{kim2025rainbowpaddingmitigatingearly}, block decoding drifts toward the preset length, and
SRD holds a stable length distribution at every preset generation length. Its outputs are also the densest
(\applink{tab:density}{Table~\ref{tab:density}} in the Appendix), so the low degeneration reflects real content rather
than compressible filler \citep{shaib2024standardizing}. The two extra baselines inherit the two
failure modes of the Diagnosis: $\rho$-EOS holds a flat but high degeneration rate dominated by
empty outputs, and AdaBlock repeats more as the length grows, the same pattern as the fixed block.

\subsection{Accuracy Rises as Degeneration Is Mitigated}
Mitigated degeneration converts into accuracy. SRD reaches the best accuracy in every
IFEval and COLLIE column on both models, and its accuracy is stable where the baselines
fall: on IFEval it holds 57.9 / 61.9 / 57.9 on LLaDA-8B-Instruct and 60.1 / 61.4 / 60.1 on Dream, while global decoding drops to 33.8 and 21.3.
Paired bootstrap 95\% confidence intervals over prompts (\applink{app:K}{Appendix K}) confirm the gains over block decoding on COLLIE
(+12.0 points at length 1024 on LLaDA-8B-Instruct, CI [8.0, 16.0]) and on Dream's IFEval (+8.5 to +10.4 points), and the reduction
in degeneration (IFEval at 1024: $-$15.0 points, CI [$-$18.3, $-$11.6]). On IFBench and MulDimIF, SRD keeps accuracy on par with
or above the strongest baseline while lowering its degeneration in every column. SRD never produces an empty output, whereas 17 to 26\%
of global-decoding outputs on IFBench are empty.

\textbf{Closest methods and speed.} Against the closest training-free alternatives on IFEval at length 1024 (\applink{tab:closest}{Table~\ref{tab:closest}} in the Appendix),
DAEDAL (official code) reaches 56.4\% accuracy with 15.3\% degeneration on LLaDA-8B-Instruct and 52.3\% with 17.0\% on Dream, and
suffix anchoring (our reimplementation, anchored at the canvas end) 47.9\% with 44.0\% and 21.8\% with 52.1\%, versus 57.9\% with 8.9\% and 60.1\% with 5.0\% for SRD. At this length SRD also needs fewer forward passes than block
decoding on all four benchmarks (178 versus 220 on IFEval), about 19 versus 24\,s per prompt on one A100-80GB. NFE and TPF of every
strategy are in \applink{tab:speed}{Table~\ref{tab:speed}} and \applink{tab:dream-nfe}{Table~\ref{tab:dream-nfe}} in the Appendix.

\subsection{Ablation 1: The Release Curve Choice}
The progressive release provides the length robustness. Removing it leaves the suppression curve of
Equation~\ref{eq:window} alone, and Table~\ref{tab:ablation} shows the result on IFEval:
degeneration increases with length from 10.7\% to 23.7\%, the same pattern as block decoding, while
the full field keeps both metrics roughly constant, because the matured far positions are released
late rather than suppressed for the whole decode \citep{li2026diffusionlanguagemodelsknow}.

\begin{table}[!h]
\centering
\small
\setlength{\tabcolsep}{5pt}
\begin{tabular}{@{}l|ccc@{}}
\toprule
IFEval, LLaDA-Instruct & 256 & 512 & 1024 \\
\midrule
\multicolumn{4}{@{}l}{\textit{Accuracy (\%), higher is better}} \\
Suppression only & 57.7 & 59.5 & \textbf{58.6} \\
SRD (full) & \textbf{57.9} & \textbf{61.9} & 57.9 \\
\midrule
\multicolumn{4}{@{}l}{\textit{Degeneration (\%), lower is better}} \\
Suppression only & 10.7 & 19.8 & 23.7 \\
SRD (full) & \textbf{9.2} & \textbf{10.2} & \textbf{8.9} \\
\bottomrule
\end{tabular}
\caption{\textbf{Ablation of the progressive release} on LLaDA-8B-Instruct IFEval.}
\label{tab:ablation}
\end{table}

SRD also needs no tuned release curve. To test this, we replace the logistic gate of
Equation~\ref{eq:gate} with a slope-matched linear ramp, $g_0^{\mathrm{lin}}(\rho) = \mathrm{clip}\bigl(\tfrac{1}{2} + \tfrac{\kappa}{4}(\rho - \rho_c),\ 0,\ 1\bigr)$,
and, separately, replace the position-space progress of Equation~\ref{eq:rho} with the mask-ratio
progress $\rho^{\mathrm{mask}} = 1 - |\mathcal{M}^{(t)}|/L$, which dilutes as the preset length $L$ grows. Table~\ref{tab:gate} shows the result: the linear
ramp moves accuracy by under two points, while the mask-ratio progress nearly doubles
degeneration to 21.3. The shape of the gate is therefore free, and the position-space
progress coordinate is what carries the robustness. 

\begin{table}[!h]
\centering
\small
\setlength{\tabcolsep}{5pt}
\begin{tabular}{@{}l|cc@{}}
\toprule
IFEval subset, LLaDA-Instruct, 512 & Acc. & Degen. \\
\midrule
SRD (main configuration) & \textbf{62.7} & \textbf{11.3} \\
Linear gate & 61.0 & 10.7 \\
Mask-ratio progress & 59.0 & 21.3 \\
\bottomrule
\end{tabular}
\caption{\textbf{Release-gate variants} on a 300-prompt IFEval subset at length 512, with the main-table SRD configuration in bold.}
\label{tab:gate}
\end{table}

\subsection{Ablation 2: Robustness to the Confidence Definition}
SRD rescales the confidence after it is computed, so it works with any confidence definition. With the top-1/top-2 margin or
Dream's entropy score \citep{ye2025dream7bdiffusionlarge} it keeps 58--60\% accuracy (62.7\% with the maximum probability), and with
top-$p$ sampling \citep{holtzman2020curiouscaseneuraltext} it lowers degeneration further to 2.3\%, since sampling breaks the
deterministic repetition loops of greedy prediction \citep{zhang2026differencestextgenerateddiffusion} (\applink{tab:conf}{Table~\ref{tab:conf}} in the Appendix).

\subsection{Ablation 3: Hyperparameter Sensitivity}
Varying each field hyperparameter around the paper setting on the same subset (29 variants, \applink{tab:hp}{Table~\ref{tab:hp}} in the Appendix) shows
that SRD needs no tuning of the field's shape: $P$, $\delta$, $q$, and $S$ from 6 to 48 move accuracy by at most about four points and
degeneration by about one. The three parameters that time the release are the sensitive ones: a flat gate ($\kappa{=}5$) or a late
center ($\rho_c{=}0.9$) raises degeneration to about 20, and $\theta$ shifts the end estimate. SRD's robustness therefore comes from when it
releases, not from a tuned curve shape.

\section{Conclusion}
We propose a training-free parallel decoding strategy that multiplies each token's confidence by a factor before thresholding, using the token's distance from the unmasked prefix and how far decoding has progressed. Suppressing far-ahead positions early stops the premature EOS unmasking through which global decoding truncates the output, and releasing them late avoids the repetition of block decoding. On LLaDA-8B-Instruct and Dream-v0-Instruct-7B and four open-ended benchmarks, SRD makes degeneration independent of the preset generation length: it is the least degenerate strategy in every setting, holds its accuracy where the baselines collapse, and needs fewer forward passes than block decoding at long lengths, all with a single hyperparameter setting shared across every model, benchmark, and length.

\section*{Acknowledgments}
This work was supported by the Key R\&D Program of Zhejiang (Grant No.\ 2025C01104) and the Scientific Research
Project of Westlake University (Grant No.\ WU2026A002).

\bibliography{aaai2027}

\setcounter{table}{0}
\renewcommand{\thetable}{A\arabic{table}}
\setcounter{figure}{0}
\renewcommand{\thefigure}{A\arabic{figure}}
\renewcommand{\thealgorithm}{A\arabic{algorithm}}
\twocolumn[{%
\appdest{fig:qualitative}
\centering
\includegraphics[width=\textwidth]{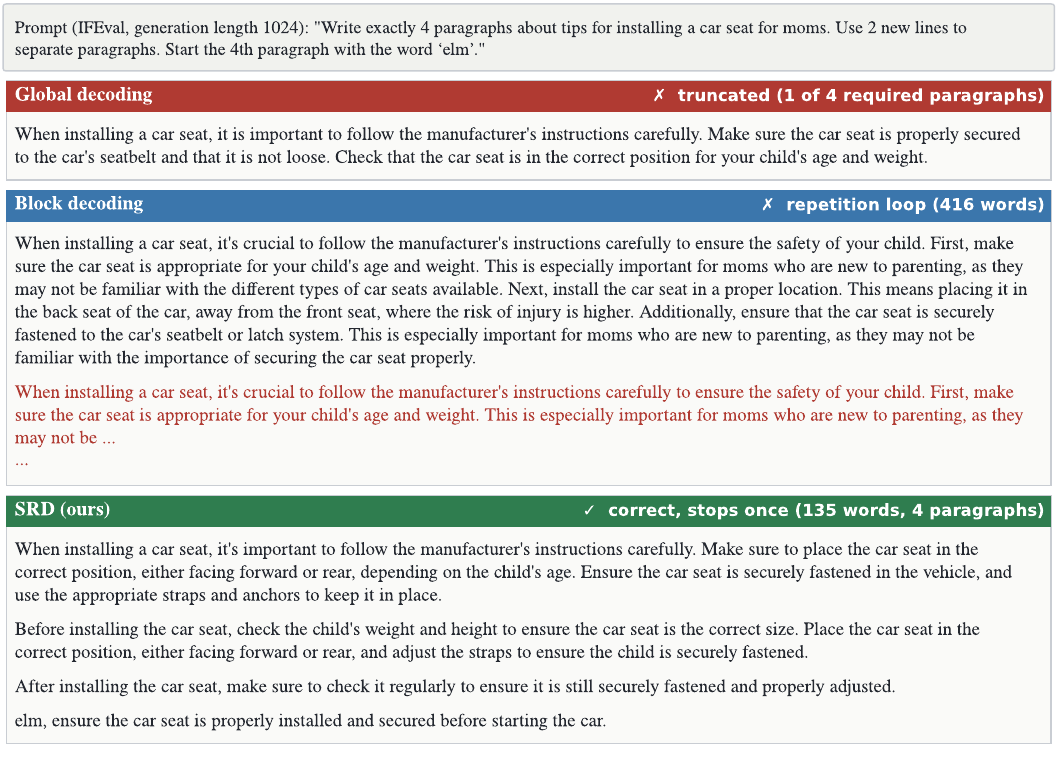}
\captionof{figure}{\textbf{One IFEval prompt, three decoding strategies,} LLaDA-8B-Instruct at
length 1024: global decoding truncates after one of the four required paragraphs, block decoding
repeats its first paragraph word for word (red) to 416 words, and SRD writes exactly four
paragraphs.}
\label{fig:qualitative}
\vspace{4pt}
}]
\appendix
\raggedbottom

\section{\appdest{app:A}Appendix A: Qualitative Example}
Figure~\ref{fig:qualitative} shows the three strategies on one IFEval prompt. Global decoding
commits the trailing EOS early and back-contagion (Figure~\ref{fig:backcontagion}) truncates the
output after one paragraph of the required four. Block decoding sees no termination signal
inside its window and repeats its first paragraph word for word. SRD suppresses the trailing EOS
while the content is written and releases it at the end estimate.

\section{\appdest{app:B}Appendix B: The Full SRD Decoding Algorithm}
Algorithm~\ref{alg:srd} lists one denoising run of SRD, including the stuck-step fallback and the
stopping rule shared by every strategy in this paper.

\begin{algorithm}[!t]
\appdest{alg:srd}
\caption{Suppress-Release Decoding (one sequence)}
\label{alg:srd}
\scriptsize
\begin{algorithmic}[1]
\REQUIRE model $p_\theta$, prompt, preset length $L$, threshold $\tau$, field parameters $S, P, \theta, \kappa, \rho_c, \delta, q$
\STATE $\mathbf{x} \leftarrow \text{prompt} \oplus [\texttt{MASK}]^{L}$
\WHILE{$\mathcal{M} = \{i : x_i = \texttt{[MASK]}\} \neq \emptyset$}
\STATE predict $p_\theta(\cdot \mid \mathbf{x}, i)$ for all $i \in \mathcal{M}$
\STATE $c_i \leftarrow$ confidence, $\hat{x}_i \leftarrow$ argmax token
\STATE $F \leftarrow \min \mathcal{M}$
\STATE $d_i \leftarrow \max(0, i - F)$ for all $i \in \mathcal{M}$
\STATE $\hat{E} \leftarrow$ leftmost $j$ whose masked suffix is at least a fraction $\theta$ EOS (Eq.~\ref{eq:ehat}), or $L$ if no such $j$ exists
\STATE $\rho \leftarrow \min(1, F / \hat{E})$
\STATE $S(\rho) \leftarrow S + \max(0, \hat{E} - F + \delta)\,\rho^{q}$
\STATE $w_i \leftarrow 1 / (1 + (d_i / S(\rho))^{P})$
\STATE $g_0 \leftarrow \sigma(\kappa(\rho - \rho_c))$
\STATE $\tilde{c}_i \leftarrow c_i \cdot \bigl(g_0 + (1 - g_0)\,w_i\bigr)$
\STATE $\mathcal{A} \leftarrow \{\, i \in \mathcal{M} : \tilde{c}_i > \tau \,\}$
\IF{$\mathcal{A} = \emptyset$}
\STATE $\mathcal{C} \leftarrow$ the non-EOS positions ($\hat{x}_i \neq \texttt{EOS}$) among the eight leftmost masked positions
\STATE \textbf{if} $\mathcal{C} = \emptyset$ \textbf{then} $\mathcal{C} \leftarrow \{\, i \in \mathcal{M} : \hat{x}_i \neq \texttt{EOS} \,\}$
\STATE \textbf{break} \textbf{if} $\mathcal{C} = \emptyset$ \hfill $\triangleright$ every masked position predicts EOS: the answer is complete
\STATE $\mathcal{A} \leftarrow \{\arg\max_{i \in \mathcal{C}} \tilde{c}_i\}$ \hfill $\triangleright$ fallback: one non-EOS position, never a forced termination
\ENDIF
\STATE $x_i \leftarrow \hat{x}_i$ for all $i \in \mathcal{A}$
\STATE \textbf{break} \textbf{if} every position before the first committed EOS is committed \hfill $\triangleright$ the settled prefix ends the output
\ENDWHILE
\RETURN the text of $\mathbf{x}$ before the first committed EOS
\end{algorithmic}
\end{algorithm}

\section{\appdest{app:C}Appendix C: Back-Contagion and the Planted EOS}
Table~\ref{tab:trunc-cases} lists individual back-contagion flips under global decoding, with
each pre-flip argmax token, its peak confidence, and the EOS rise that flips it.

\begin{table}[H]
\appdest{tab:trunc-cases}
\centering
\footnotesize
\renewcommand{\arraystretch}{0.92}
\setlength{\tabcolsep}{2pt}
\begin{tabular}{@{}cclcccc@{}}
\toprule
Task & Pos. & Argmax & Content & $\Delta$EOS & Flip & Tail EOS \\
\midrule
\#6 & 6 & ``river'' & $0.35{\rightarrow}0.28$ & $+0.31$ & 107 / 124 & 96\% \\
\#25 & 11 & ``haps'' & $0.44{\rightarrow}0.37$ & $+0.59$ & 81 / 88 & 98\% \\
\#67 & 31 & ``agree'' & $0.32{\rightarrow}0.18$ & $+0.20$ & 136 / 161 & 92\% \\
\#81 & 41 & ``the'' & $0.36{\rightarrow}0.25$ & $+0.48$ & 103 / 106 & 91\% \\
\bottomrule
\end{tabular}
\caption{\textbf{Back-contagion cases under global decoding} on LLaDA-8B-Instruct IFEval at length 512: left positions flipped to EOS by the tail-driven EOS rise.}
\label{tab:trunc-cases}
\end{table}

The planted EOS of Table~\ref{tab:eosinject} keeps instruction accuracy intact wherever the output is
not emptied by it: on the prompts with a non-empty output it reaches 56.0\% versus 57.8\% for plain
block decoding, a difference within noise. For 39 prompts the planted EOS empties the output, which
brings the overall accuracy to 51.9\% versus 56.4\%.

\section{\appdest{app:D}Appendix D: Hyperparameter Sweep}
Table~\ref{tab:hp} reports the full sweep of Ablation~3. We read every variant on four columns,
accuracy, degeneration, median length, and the share of very short outputs, because output length
exposes behavior that the two scalar metrics compress: at $S{=}738$ the horizon spans the whole canvas,
accuracy and degeneration barely move, and the median length falls from 105 to 70 tokens, the
truncation pattern of global decoding. A flat gate ($\kappa{=}5$) or a late center ($\rho_c{=}0.9$)
pads to a near-full canvas (506 and 432 tokens), and $\theta$ shifts the stop position monotonically.
The travel parameters are guarded on both ends: $q{=}0$ is held by the $\hat{E}$ anchor and $\delta{=}512$
by the $\rho^{q}$ delay. We chose the default jointly on all four columns. Among release curves of
equal effect (Table~\ref{tab:gate}) we keep the logistic gate because it is smooth everywhere, so the field
stays differentiable in $\rho$ and can serve as a training-time objective, and because the Butterworth
curve is itself a logistic in log distance, so both axes of the field share one saturating family
\citep{butterworth1930theory}.

\begin{table}[!t]
\appdest{tab:hp}
\centering
\footnotesize
\renewcommand{\arraystretch}{0.92}
\setlength{\tabcolsep}{4pt}
\begin{tabular}{@{}ll|cccc@{}}
\toprule
Parameter & Value & Acc. & Degen. & Med.\ tok. & $<$20 tok.\,\% \\
\midrule
Paper setting & & \textbf{62.7} & \textbf{11.3} & \textbf{105} & \textbf{10.7} \\
\midrule
\multirow{5}{*}{$S$} & 6 & 62.3 & 10.7 & 112 & 11.0 \\
 & 48 & 62.3 & 11.0 & 118 & 10.7 \\
 & 96 & 58.7 & 11.3 & 123 & 11.0 \\
 & 192 & 60.7 & 11.0 & 120 & 13.0 \\
 & 738 & 60.0 & 8.0 & 70 & 15.3 \\
\midrule
\multirow{2}{*}{$P$} & 2 & 61.7 & 12.0 & 106 & 10.7 \\
 & 10 & 62.3 & 10.7 & 105 & 10.7 \\
\midrule
\multirow{4}{*}{$\theta$} & 0.3 & 60.3 & 10.7 & 72 & 12.7 \\
 & 0.45 & 60.7 & 9.7 & 88 & 11.0 \\
 & 0.75 & 60.3 & 12.7 & 157 & 8.3 \\
 & 0.9 & 61.0 & 15.7 & 217 & 6.0 \\
\midrule
\multirow{5}{*}{$\kappa$} & 5 & 60.3 & 20.7 & 506 & 5.0 \\
 & 10 & 62.7 & 12.0 & 138 & 8.3 \\
 & 15 & 61.7 & 10.7 & 119 & 9.7 \\
 & 30 & 61.0 & 10.0 & 118 & 10.3 \\
 & 40 & 61.0 & 11.7 & 104 & 10.7 \\
\midrule
\multirow{4}{*}{$\rho_c$} & 0.5 & 61.0 & 11.0 & 100 & 10.0 \\
 & 0.6 & 61.7 & 11.7 & 110 & 10.7 \\
 & 0.8 & 60.7 & 11.3 & 122 & 10.0 \\
 & 0.9 & 60.0 & 20.3 & 432 & 5.0 \\
\midrule
\multirow{5}{*}{$\delta$} & 0 & 60.0 & 11.0 & 119 & 10.0 \\
 & 2 & 60.3 & 11.0 & 120 & 10.0 \\
 & 8 & 60.7 & 10.7 & 121 & 10.0 \\
 & 16 & 61.7 & 10.7 & 110 & 9.7 \\
 & 512 & 59.0 & 10.7 & 113 & 10.3 \\
\midrule
\multirow{4}{*}{$q$} & 0 & 61.0 & 12.3 & 130 & 10.0 \\
 & 1 & 60.7 & 11.0 & 117 & 10.0 \\
 & 2 & 61.7 & 11.3 & 117 & 10.0 \\
 & 8 & 60.3 & 10.7 & 116 & 10.0 \\
\bottomrule
\end{tabular}
\caption{\textbf{Single-parameter sweep around the paper setting} ($S{=}12$, $P{=}6$, $\theta{=}0.6$, $\kappa{=}20$, $\rho_c{=}0.7$, $\delta{=}4$, $q{=}4$) on IFEval prompts 0--299 at length 512 with LLaDA-8B-Instruct. The horizon is $h \approx 0.69 S$.}
\label{tab:hp}
\end{table}

\section{\appdest{app:E}Appendix E: Information Density and Speed}
Table~\ref{tab:density} reports the information density averaged over the four benchmarks. It
is read together with output length, because a short truncated output is naturally dense.

\begin{table}[!t]
\appdest{tab:density}
\centering
\footnotesize
\renewcommand{\arraystretch}{0.92}
\setlength{\tabcolsep}{4pt}
\begin{tabular}{@{}l|ccc|ccc@{}}
\toprule
Information & \multicolumn{3}{c|}{LLaDA-Instruct} & \multicolumn{3}{c}{LLaDA-1.5} \\
density $\uparrow$ & 256 & 512 & 1024 & 256 & 512 & 1024 \\
\midrule
Global decoding & 0.33 & 0.29 & 0.33 & 0.40 & 0.41 & 0.43 \\
Block decoding & 0.48 & 0.44 & 0.43 & 0.50 & 0.47 & 0.45 \\
SRD (ours) & \textbf{0.54} & \textbf{0.54} & \textbf{0.57} & \textbf{0.54} & \textbf{0.53} & \textbf{0.55} \\
\bottomrule
\end{tabular}
\caption{\textbf{Information density,} distinct-4 divided by the gzip ratio, averaged over the four benchmarks.}
\label{tab:density}
\end{table}

Table~\ref{tab:speed} reports decoding speed in forward passes per task (NFE) and tokens per
forward (TPF). At length 1024, SRD needs fewer forward passes than block decoding and AdaBlock on
every benchmark, and its TPF is second only to global decoding, whose speed partly comes from
finishing early on truncated outputs.

\begin{table}[!t]
\appdest{tab:speed}
\centering
\scriptsize
\renewcommand{\arraystretch}{0.95}
\setlength{\tabcolsep}{1.2pt}
\begin{tabular}{@{}ll|ccccc@{}}
\toprule
 & & Global & Block & $\rho$-EOS & AdaBlock & SRD \\
\midrule
IFEval & NFE$\downarrow$ & 118/154/142 & 135/198/220 & \textbf{96}/\textbf{112}/\textbf{114} & 137/201/222 & 137/182/178 \\
 & TPF$\uparrow$ & \textbf{2.2}/\textbf{3.3}/\textbf{7.2} & 1.4/1.6/2.0 & 1.6/1.7/1.8 & 1.4/1.5/1.9 & 2.0/2.8/5.7 \\
\midrule
IFBench & NFE$\downarrow$ & 106/138/132 & 125/188/206 & \textbf{85}/\textbf{90}/\textbf{93} & 124/186/210 & 125/173/186 \\
 & TPF$\uparrow$ & \textbf{2.4}/\textbf{3.7}/\textbf{7.8} & 1.5/1.7/2.3 & 1.6/1.8/1.9 & 1.5/1.6/2.1 & 2.0/2.9/5.5 \\
\midrule
MulDimIF & NFE$\downarrow$ & 128/168/146 & 130/180/192 & \textbf{111}/\textbf{138}/\textbf{143} & 133/184/200 & 137/189/176 \\
 & TPF$\uparrow$ & \textbf{2.0}/\textbf{3.1}/\textbf{7.0} & 1.4/1.5/1.9 & 1.5/1.7/1.8 & 1.4/1.5/1.8 & 1.9/2.7/5.8 \\
\midrule
COLLIE & NFE$\downarrow$ & 84/\textbf{82}/\textbf{80} & 106/124/116 & \textbf{81}/\textbf{82}/\textbf{82} & 106/118/111 & 94/104/95 \\
 & TPF$\uparrow$ & \textbf{3.0}/\textbf{6.2}/\textbf{12.8} & 1.3/1.4/1.4 & 1.4/1.4/1.4 & 1.3/1.3/1.5 & 2.7/4.9/10.8 \\
\bottomrule
\end{tabular}
\caption{\textbf{Decoding speed on LLaDA-8B-Instruct} at lengths 256/512/1024, bold = fastest per length.}
\label{tab:speed}
\end{table}

\section{\appdest{app:F}Appendix F: Block Decoding as a Limiting Case}
\begin{figure}[H]
\appdest{fig:blockfield}
\centering
\includegraphics[width=0.8\columnwidth]{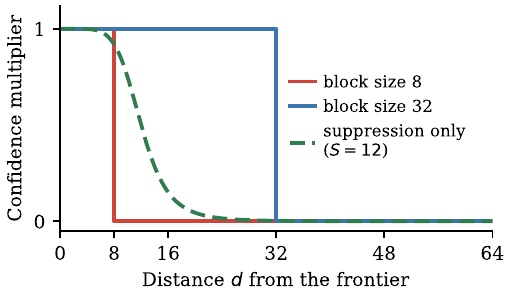}
\caption{\textbf{The hard field implied by block decoding} for block sizes 8 and 32, next to the
suppression curve ($S{=}12$): block decoding sets the confidence multiplier to one inside the
current block and zero outside, whatever rule defines the boundary.}
\label{fig:blockfield}
\end{figure}

Block decoding is a limiting case of the SRD field (Equation~\ref{eq:field}): a hard window
($P \to \infty$) with no release ($h \equiv S$, $g_0 \equiv 0$), where $S$ is the block width, up to
the alignment of the window with fixed block boundaries. It is a frontier-aligned hard window, as
opposed to the block-factorized model of \citet{arriola2025blockdiffusioninterpolatingautoregressive}.
Figure~\ref{fig:blockfield} draws this hard field for block sizes 8 and 32 against the smooth suppression
curve. Block variants differ only in how the boundary is defined, a fixed grid, a sliding window, a
delimiter cut, or a semantic one \citep{nie2025largelanguagediffusionmodels,
arriola2025blockdiffusioninterpolatingautoregressive, luo2026dsbdynamicslidingblock,
lu2026adablockdllmsemanticawarediffusionllm}, and each sets the confidence multiplier to zero outside
the boundary, a hard suppression curve with no release. Convolutional decoding
\citep{seo2025fastfluentdiffusionlanguage} also softens locality, weighting positions by the local
pattern of unmasked tokens. SRD adds what all of these lack, a release timed by the model's own end
estimate.

\section{\appdest{app:G}Appendix G: Robustness to the Confidence Definition}
Table~\ref{tab:conf} details Ablation~2 on IFEval prompts 0--299 at length 512, with the threshold
$\tau{=}0.9$ throughout. The top-1/top-2 margin is the gap between the two highest predicted
probabilities, and Dream's entropy score maps the negative entropy to $(0,1]$ as $\exp(-H)$
\citep{ye2025dream7bdiffusionlarge}. No variant collapses, and top-$p$ sampling
\citep{holtzman2020curiouscaseneuraltext} lowers degeneration further because sampling breaks the
deterministic repetition loops of greedy prediction \citep{zhang2026differencestextgenerateddiffusion}.

\begin{table}[H]
\appdest{tab:conf}
\centering
\small
\setlength{\tabcolsep}{5pt}
\begin{tabular}{@{}l|cc@{}}
\toprule
IFEval subset, LLaDA-Instruct, 512 & Acc. & Degen. \\
\midrule
SRD (main configuration) & \textbf{62.7} & 11.3 \\
Margin confidence & 60.0 & 12.0 \\
Entropy confidence & 58.0 & 15.7 \\
Top-$p$ sampling ($p{=}0.9$) & 53.3 & \textbf{2.3} \\
\bottomrule
\end{tabular}
\caption{\textbf{Confidence and prediction variants} on IFEval prompts 0--299 at length 512.}
\label{tab:conf}
\end{table}

\section{\appdest{app:H}Appendix H: Results on LLaDA-1.5}
Table~\ref{tab:l15} repeats the main comparison on LLaDA-1.5 \citep{zhu2025llada15variancereducedpreference}
with the same SRD hyperparameters. SRD has the lowest degeneration in 11 of the 12 columns (two of them
shared with AdaBlock) and the highest accuracy in 10 (three of them shared).

\begin{table}[H]
\appdest{tab:l15}
\centering
\footnotesize
\renewcommand{\arraystretch}{0.92}
\setlength{\tabcolsep}{3.2pt}
\begin{tabular}{@{}ll|ccccc@{}}
\toprule
LLaDA-1.5 & Length & Global & Block & $\rho$-EOS & AdaBlock & SRD \\
\midrule
\multicolumn{7}{@{}l}{\textbf{Accuracy} (\%), higher is better} \\
\multirow{3}{*}{IFEval} & 256 & 53.4 & 59.9 & 48.2 & 60.1 & \textbf{61.4} \\
 & 512 & 48.8 & 60.3 & 46.8 & 60.8 & \textbf{63.4} \\
 & 1024 & 43.4 & 59.3 & 46.6 & 59.3 & \textbf{62.7} \\
\cmidrule(l){1-7}
\multirow{3}{*}{IFBench} & 256 & \textbf{22.3} & 20.0 & 18.7 & 20.0 & 21.0 \\
 & 512 & \textbf{21.0} & 19.7 & 18.0 & 19.3 & \textbf{21.0} \\
 & 1024 & 18.3 & 19.0 & 19.3 & \textbf{20.3} & \textbf{20.3} \\
\cmidrule(l){1-7}
\multirow{3}{*}{MulDimIF} & 256 & 34.4 & 34.4 & 26.6 & \textbf{34.6} & \textbf{34.6} \\
 & 512 & 29.2 & 34.0 & 26.2 & 32.6 & \textbf{35.0} \\
 & 1024 & 28.6 & 36.0 & 26.2 & 35.2 & \textbf{36.6} \\
\cmidrule(l){1-7}
\multirow{3}{*}{COLLIE} & 256 & 17.0 & 30.3 & 32.0 & 25.7 & \textbf{33.0} \\
 & 512 & 16.3 & 19.0 & \textbf{32.0} & 19.0 & 29.0 \\
 & 1024 & 14.7 & 18.0 & 32.0 & 17.7 & \textbf{35.3} \\
\midrule
\multicolumn{7}{@{}l}{\textbf{Degeneration} (\%), lower is better} \\
\multirow{3}{*}{IFEval} & 256 & 13.7 & 7.6 & 18.5 & 8.5 & \textbf{7.0} \\
 & 512 & 14.0 & 15.7 & 20.5 & 14.8 & \textbf{9.2} \\
 & 1024 & 13.1 & 18.9 & 22.2 & 21.4 & \textbf{8.7} \\
\cmidrule(l){1-7}
\multirow{3}{*}{IFBench} & 256 & 14.3 & 5.7 & 11.7 & 6.0 & \textbf{5.0} \\
 & 512 & 21.3 & 10.7 & 14.0 & 12.3 & \textbf{5.3} \\
 & 1024 & 23.3 & 20.3 & 16.7 & 20.0 & \textbf{8.7} \\
\cmidrule(l){1-7}
\multirow{3}{*}{MulDimIF} & 256 & 6.6 & 2.4 & 7.6 & \textbf{1.6} & 2.6 \\
 & 512 & 10.8 & 5.2 & 9.4 & \textbf{3.6} & \textbf{3.6} \\
 & 1024 & 11.6 & 9.7 & 9.8 & 9.0 & \textbf{3.6} \\
\cmidrule(l){1-7}
\multirow{3}{*}{COLLIE} & 256 & 49.0 & 1.0 & 10.3 & 1.3 & \textbf{0.0} \\
 & 512 & 51.7 & 1.0 & 10.0 & \textbf{0.7} & \textbf{0.7} \\
 & 1024 & 53.7 & 2.0 & 10.0 & 2.0 & \textbf{0.0} \\
\bottomrule
\end{tabular}
\caption{\textbf{LLaDA-1.5 at generation lengths 256, 512, and 1024,} with the same protocol as Table~\ref{tab:main}.}
\label{tab:l15}
\end{table}

\section{\appdest{app:I}Appendix I: Prompts Never Used for Tuning}
All hyperparameters were selected on IFEval prompts 0--299 with LLaDA-8B-Instruct at length 512.
Table~\ref{tab:heldout} reports the remaining 241 IFEval prompts, which never entered tuning. SRD's
margin in degeneration over block decoding is as large as on the tuning prompts and grows with the
generation length, from 1.7 to 17.0 points, at equal or higher accuracy. Every other benchmark, model,
and length in this paper also uses the setting without any retuning.

\begin{table}[!t]
\appdest{tab:heldout}
\centering
\small
\setlength{\tabcolsep}{4pt}
\begin{tabular}{@{}l|ccc|ccc@{}}
\toprule
241 held-out & \multicolumn{3}{c|}{Accuracy (\%) $\uparrow$} & \multicolumn{3}{c}{Degeneration (\%) $\downarrow$} \\
IFEval prompts & 256 & 512 & 1024 & 256 & 512 & 1024 \\
\midrule
Block decoding & \textbf{58.5} & 58.5 & 54.4 & 10.0 & 17.8 & 26.1 \\
SRD (ours) & \textbf{58.5} & \textbf{61.0} & \textbf{54.8} & \textbf{8.3} & \textbf{8.7} & \textbf{9.1} \\
\bottomrule
\end{tabular}
\caption{\textbf{IFEval prompts never used for tuning} (items 300--540), LLaDA-8B-Instruct.}
\label{tab:heldout}
\end{table}

\section{\appdest{app:J}Appendix J: Closest Methods and the Fallback}
Table~\ref{tab:closest} compares SRD with the closest training-free alternatives on IFEval at length 1024, on
both models. Suffix anchoring \citep{park2026confidencemisleadssuffixanchoring} has no public code, so we
reimplemented it with the anchor at the canvas end. On LLaDA-8B-Instruct the anchor sits far beyond the answer
and pulls content toward it, which fills the canvas (44.0\% degeneration, accuracy 10.0 points below SRD, 95\%
CI [$-$14.6, $-$5.4]). On Dream it inherits the early termination of global decoding, on which it is built:
51.9\% of its outputs are empty, close to the 53.2\% of global decoding, and it trails SRD by 38.3 accuracy
points [$-$42.7, $-$33.8]. DAEDAL \citep{li2025fixedtrainingfreevariablelengthdenoising}, run with its
official code and the maximum length capped at the canvas, matches block decoding in accuracy on
LLaDA-8B-Instruct but repeats more than SRD (15.3\% versus 8.9\% degeneration, CI of the difference [3.5,
9.4]). On Dream, where the only change to the official code passes its padding mask in the boolean form
Dream's attention expects, DAEDAL trails SRD by 7.8 accuracy points [$-$11.8, $-$3.7] and degenerates 12.0
points more [9.1, 15.2], again mostly through repetition loops, while taking 189 forward passes per prompt
against 113 for SRD.

The second row of Table~\ref{tab:closest} isolates SRD's EOS-free fallback. Global decoding given the same
fallback removes nearly all empty outputs and matches SRD's degeneration on LLaDA-8B-Instruct (8.7\% versus
8.9\%, CI of the difference [$-$2.0, 1.7]), but it does so by ending early: its answers are about half as
long as SRD's (median 34 versus 65 words), and it trails SRD by 5.0 accuracy points [$-$8.7, $-$1.3]. On
Dream it trails by 14.1 points with answers four times shorter (median 15 versus 60 words). The fallback keeps
an uncertain step from terminating the output, and the field decides how far the content extends before the
end is released. The field with an ordinary fallback, in turn, lets uncertain steps commit EOS and drops
LLaDA-8B-Instruct to 48.8\% accuracy at length 1024, versus 57.9\% for SRD.
Both parts are needed. A simple hybrid that switches from block to global decoding once $\rho \ge 0.7$ is on
par with SRD at length 512 (60.4\% versus 61.9\%) but 6.1 points below it at length 1024, and replacing the
end estimate by one that cannot move toward the frontier raises SRD's degeneration from 8.9\% to 20.9\% at equal accuracy,
so the early release on oversized canvases is part of what keeps the output clean.

\begin{table}[!t]
\appdest{tab:closest}
\centering
\footnotesize
\setlength{\tabcolsep}{3.2pt}
\begin{tabular}{@{}l|cc|cc@{}}
\toprule
IFEval, length 1024 & \multicolumn{2}{c|}{LLaDA-Instruct} & \multicolumn{2}{c}{Dream-Instruct} \\
 & Acc.\ $\uparrow$ & Degen.\ $\downarrow$ & Acc.\ $\uparrow$ & Degen.\ $\downarrow$ \\
\midrule
Global decoding & 33.8 & 21.8 & 21.3 & 53.2 \\
Global + EOS-free fallback & 52.9 & \textbf{8.7} & 46.0 & 8.1 \\
Block decoding & 56.4 & 23.8 & 51.4 & 25.0 \\
Suffix anchoring & 47.9 & 44.0 & 21.8 & 52.1 \\
DAEDAL & 56.4 & 15.3 & 52.3 & 17.0 \\
SRD (ours) & \textbf{57.9} & 8.9 & \textbf{60.1} & \textbf{5.0} \\
\bottomrule
\end{tabular}
\caption{\textbf{Closest methods and the fallback} on IFEval at length 1024. Global decoding, block decoding,
and SRD are the runs of Table~\ref{tab:main}. On Dream, DAEDAL passes its padding mask in boolean form, the
only change to the official code.}
\label{tab:closest}
\end{table}

\section{\appdest{app:K}Appendix K: Paired Bootstrap Confidence Intervals}
Table~\ref{tab:ci} reports SRD minus block decoding on Dream with paired bootstrap 95\% confidence
intervals over prompts (10{,}000 resamples). SRD's lower degeneration is significant in all 12 settings, and
its accuracy gain is significant on IFEval and COLLIE at every length. Against AdaBlock, the strongest baseline
on Dream's IFBench and MulDimIF, SRD matches the accuracy (every interval includes zero, with differences from
$-$1.0 to +1.6 points) and lowers degeneration significantly in all six settings, from $-$2.0 [$-$3.8, $-$0.2]
on MulDimIF at length 256 to $-$21.3 [$-$26.0, $-$16.7] on IFBench at length 1024. Against $\rho$-EOS, which
shares SRD's COLLIE accuracy at lengths 256 and 1024, SRD's degeneration is lower by 29.0 [24.0, 34.3] and
30.7 [25.3, 36.0] points. On LLaDA-8B-Instruct, the accuracy gain
on COLLIE is significant at every length (+6.3 [2.7, 10.0], +10.7 [7.0, 14.3], and +12.0 [8.0, 16.0] at
lengths 256, 512, and 1024), IFEval accuracy is on par with block decoding (+0.4, +3.1, and +1.5, with
intervals that include zero), and degeneration on IFEval at length 1024 drops by 15.0 points [11.6, 18.3].

\begin{table}[H]
\appdest{tab:ci}
\centering
\footnotesize
\renewcommand{\arraystretch}{0.92}
\setlength{\tabcolsep}{4pt}
\begin{tabular}{@{}ll|cc@{}}
\toprule
Benchmark & Length & $\Delta$ Accuracy $\uparrow$ & $\Delta$ Degeneration $\downarrow$ \\
\midrule
\multirow{3}{*}{IFEval} & 256 & +8.5 [5.0, 12.0] & $-$8.5 [$-$11.5, $-$5.5] \\
 & 512 & +10.4 [6.5, 14.4] & $-$12.0 [$-$15.2, $-$8.7] \\
 & 1024 & +8.7 [4.6, 12.9] & $-$20.0 [$-$23.5, $-$16.6] \\
\cmidrule(l){1-4}
\multirow{3}{*}{IFBench} & 256 & $-$1.3 [$-$4.7, 2.0] & $-$7.3 [$-$10.7, $-$4.0] \\
 & 512 & +0.3 [$-$3.3, 4.0] & $-$11.7 [$-$16.0, $-$7.7] \\
 & 1024 & $-$1.3 [$-$5.3, 2.7] & $-$20.0 [$-$24.7, $-$15.7] \\
\cmidrule(l){1-4}
\multirow{3}{*}{MulDimIF} & 256 & $-$1.0 [$-$3.6, 1.6] & $-$2.6 [$-$4.4, $-$0.8] \\
 & 512 & $-$0.4 [$-$3.8, 3.0] & $-$6.4 [$-$8.8, $-$4.0] \\
 & 1024 & +1.0 [$-$2.2, 4.2] & $-$7.4 [$-$10.0, $-$4.8] \\
\cmidrule(l){1-4}
\multirow{3}{*}{COLLIE} & 256 & +6.7 [3.3, 10.3] & $-$32.3 [$-$37.7, $-$27.0] \\
 & 512 & +12.0 [8.3, 16.0] & $-$32.0 [$-$37.3, $-$27.0] \\
 & 1024 & +8.0 [4.3, 12.0] & $-$34.3 [$-$39.7, $-$29.0] \\
\bottomrule
\end{tabular}
\caption{\textbf{SRD minus block decoding on Dream-v0-Instruct-7B,} in points, with paired bootstrap 95\% confidence intervals over prompts.}
\label{tab:ci}
\end{table}

\section{\appdest{app:L}Appendix L: Details on Dream}
Dream-v0-Instruct-7B \citep{ye2025dream7bdiffusionlarge} is adapted from an autoregressive model, so its
output head predicts each position from the hidden state one step to its left. We shift its logits by one
position exactly as its official sampler does, and run every decoding strategy with the same threshold
$\tau{=}0.9$ and SRD with the hyperparameters selected on LLaDA-8B-Instruct, without retuning.
$\rho$-EOS and AdaBlock use their official settings. When every remaining masked position predicts EOS, the
answer is already complete and SRD returns it, which happens in 10--14\% of Dream outputs and never on LLaDA.
Table~\ref{tab:dream-nfe} reports Dream's forward passes. At length 1024 SRD needs fewer forward passes
than block decoding and AdaBlock on all four benchmarks (113 versus 179 and 178 on IFEval), while producing
no empty outputs.

\begin{table}[H]
\appdest{tab:dream-nfe}
\centering
\scriptsize
\renewcommand{\arraystretch}{0.95}
\setlength{\tabcolsep}{4pt}
\begin{tabular}{@{}l|cccc@{}}
\toprule
NFE$\downarrow$, 256/512/1024 & IFEval & IFBench & MulDimIF & COLLIE \\
\midrule
Global & 90/99/78 & 75/84/63 & 98/113/99 & 76/81/58 \\
Block & 127/176/179 & 117/159/170 & 115/143/139 & 61/73/84 \\
$\rho$-EOS & 115/143/147 & 85/99/102 & 111/134/137 & 63/64/64 \\
AdaBlock & 128/174/178 & 118/160/166 & 117/143/139 & 61/76/86 \\
SRD (ours) & 121/132/113 & 108/119/94 & 117/133/116 & 78/77/71 \\
\bottomrule
\end{tabular}
\caption{\textbf{Forward passes per task on Dream-v0-Instruct-7B.}}
\label{tab:dream-nfe}
\end{table}

\section{\appdest{app:M}Appendix M: Same-Device Latency}
To check that NFE tracks wall-clock cost, we timed IFEval at length 1024 on one idle A100-80GB in bf16.
A forward pass costs 0.11--0.12\,s under every strategy, so latency follows NFE (Table~\ref{tab:latency}),
and SRD is about 20\% faster than block decoding and AdaBlock.

\begin{table}[H]
\appdest{tab:latency}
\centering
\small
\setlength{\tabcolsep}{4pt}
\begin{tabular}{@{}l|cccc@{}}
\toprule
IFEval, 1024 & Global & Block & AdaBlock & SRD \\
\midrule
NFE & 142 & 220 & 222 & 178 \\
Seconds per prompt & $\sim$17 & $\sim$24 & $\sim$25 & $\sim$19 \\
\bottomrule
\end{tabular}
\caption{\textbf{Same-device latency} on one A100-80GB, LLaDA-8B-Instruct.}
\label{tab:latency}
\end{table}

\end{document}